\documentclass[11pt,letterpaper]{article}
\usepackage[margin=1in]{geometry}
\usepackage{times}
\usepackage{helvet}
\usepackage{courier}
\usepackage[hyphens]{url}
\usepackage{graphicx}
\usepackage[round]{natbib}
\usepackage{caption}
\usepackage{amsmath,amssymb,amsthm}
\usepackage{algorithm}
\usepackage{algpseudocode}
\newtheorem{proposition}{Proposition}
\usepackage{booktabs}
\usepackage{placeins}
\usepackage{array}
\usepackage{xcolor}
\usepackage{tikz}
\usepackage[hidelinks]{hyperref}
\hypersetup{
  pdftitle={Replay-Consistent Is Not Correct: A Case Study and a Ground-Truth Test for Decision-Certificate Verifiers},
  pdfauthor={Shivam Akhauri}
}

\title{Replay-Consistent Is Not Correct: A Case Study and a\\Ground-Truth Test for Decision-Certificate Verifiers}
\author{Shivam Akhauri\\
  SolarWinds\\
  \texttt{shivamakhauri04@gmail.com}%
  \thanks{\textcopyright{} 2026 SolarWinds. This work was done at SolarWinds.}}
\date{}

\begin{document}

\maketitle

\begin{abstract}
A verifier of an AI agent's random tool picks can accept every honest record and still certify a wrong pick. We give a three-part test for such verifiers: compare certified picks with brute force on small cases, check their distribution, and confirm that corrupted records are rejected. Its new part is an exact oracle for verifiers that score only some options. Our earlier certificate passed its replay tests, yet its engine picked the correct winner on only 1.8\% of 800 decisions on synthetic trees, about chance. We ran the last two parts on five published verifiers of randomized ML outputs, using small models. Under our reading, none accepted wrong output under a claim it states, but some raise false alarms. A toolkit's detector at its default settings flagged 3.8\% of unwatermarked texts, averaged over random keys, which breaks a stated claim if its threshold is read as a z-test. Read without its qualifier, an inference checker's claim fails on a missed edit near the end. A watermark test's p-value formula can return zero, which breaks its stated claim with false alarms, but at its defaults the effect is small. Finally, a worked example, a certificate that passes, costs about as much to check as re-running A* sampling from the committed seed, as its design implies, so it adds an auditable draw, not a saving.
\end{abstract}

\section{Introduction}

Consider an agent that must choose one of 120 weather APIs to call. It scores each option for the user's request and samples one at random, favoring higher scores, as a language model samples a token. Later, the user disputes the choice: did the agent sample API 14 fairly from its own scores, or did it pick a sponsored API and claim it was a draw?

A \emph{decision certificate} is a small record that the agent stores with each pick, so that a third party can audit the pick later. A \emph{verifier} is the program that the third party runs on it, and it returns VALID or INVALID. To make picks checkable, our certificates draw the pick as a race in which each option gets a random arrival time from a seed, so a verifier can rerun the draw (Section~\ref{sec:background}). They cannot show that the agent's scores are honest, or catch an option that the agent left out before it committed (Section~\ref{sec:cost}). What they certify is the sampling step that turns committed scores, which the agent fixes before the random value is drawn, into a pick, not how a model arrived at those scores or a tool call that a model generates.

Payment protocols and audit standards for agents record actions, but neither checks that a recorded choice was made according to its stated rule. Payment protocols such as the Agent Payments Protocol (AP2) \citep{ap2protocol2025} store signed records of who authorized an action. Audit standards such as AIUC-1, from the Artificial Intelligence Underwriting Company, require logs of agent actions \citep{aiuc2026}. Others have measured this gap. Text on merchant pages steered AP2 shopping agents in three attacks that succeeded in 56--90\% of attempts. The signatures stayed valid, because signing a transaction does not verify the decision behind it \citep{louck2026whisper}. A formal analysis of four agent payment protocols reported 40 consistency findings \citep{jiang2026payment}, but we do not test these protocols here. Our tests use synthetic trees, five published verifiers of randomized ML outputs, and tool and API picks from ToolBench, not records from these protocols.

When a decision check exists, developers usually test it on honest records that the same system produced, and they report a 100\% VALID rate. Passing that test shows that the verifier agrees with records written by the same code. It does not show that a VALID record names the right option. We call such a verifier replay-consistent. The same failure appears outside agents. An open-source raffle's verifier compared its stored rolls with themselves and never re-derived the winners. An edited winner showed ``Draw verified'' while every published winning ticket was wrong, until a fix replayed the draw \citep{brandi2026forca}.

We found this failure in our own earlier work. Our earlier certificate scheme rests on A* sampling \citep{maddison2014astar}, which provably returns the option that a full enumeration would draw while scoring only some options. Our verifier returned VALID on every honest run we tried. But when we finally compared the certified pick with the correct winner of the same draw, on trees small enough to enumerate, they agreed on only 1.8\% of decisions, near what a uniform random guess gets (Section~\ref{sec:case}).
Neither our replay tests nor our other checks compared a certified pick with the correct one.

\paragraph{Contributions.}
\begin{enumerate}
\item A test procedure for verifiers of randomized outputs, with an exact oracle for verifiers that score only some options (Section~\ref{sec:procedure}). Like
fuzzers of proof verifiers \citep{takahashi2025zkfuzz,hochrainer2025arguzz}, programs that search for inputs that break a checker, it checks a verifier
against ground truth. The seed fixes the race times, which are the options' random arrival times,
so on small cases we can enumerate every option and compare the certified winner with the correct one. Token-DiFR already re-computes each token's Gumbel-max draw over the full vocabulary under a shared seed \citep{karvonen2025difr}, so our new part is narrower: an exact oracle, a way to compute the correct answer, for verifiers that score only some of the options. It checks the search given the commitment, not whether the commitment binds, that is, whether the agent can still change a committed value after the seed is drawn. That needs its own test (Section~\ref{sec:construction}).
\item Errors that replay tests and shipped tests miss (Sections~\ref{sec:case} and~\ref{sec:external}). Ours is the only decision certificate we could test, on the synthetic trees of its own experiments. Its engine picks the correct winner on only 1.8\% of 800 decisions, near a uniform random guess, and it fails for four causes a replay test cannot see (Section~\ref{sec:case}). In a robustness audit of five published verifiers of randomized ML outputs, one, a watermark test, breaks its own stated claim, and a second, the TOPLOC inference checker, hides an error for a mode its library does not support. No shipped test catches either, and both cause false alarms. A third verifier, MarkLLM, has a violation, a break of its own stated claim, if a $z$ threshold is read as a stated z-test. TOPLOC, Kirchenbauer, SynthID-Text, and two exact samplers show no violation of a stated claim. Read against TOPLOC's paper, which gives thresholds for fp32, the mode its library does not support, that error would also be a violation. Under our reading of each claim, the only verifiers we know of that accept wrong output under their own claim are ours and the raffle's above. If TOPLOC's claim is read without its qualifier ``in our empirical evaluations'', its miss of a late swapped token also counts as accepted wrong output (Section~\ref{sec:external}).
\item A worked example, a committed-seed certificate from known parts that passes the procedure, and its cost (Sections~\ref{sec:construction} and~\ref{sec:cost}). In it, the agent commits to its scores and to limits, upper bounds on groups of scores, before it learns the seed. A correct implementation must pass, so the pass checks our code and shows that the procedure accepts correct code. The harder tests are the attacks on its limits and its commitment. We measure what checking it costs, how far a dishonest agent can exploit it, and what it saves over full re-scoring or a random re-check. Its saving over re-scoring every option comes from A* sampling, because re-running the search from the committed seed costs less than one point more than checking the record.
\end{enumerate}

\section{How a decision certificate works}\label{sec:background}

An agent that samples option $x$ with probability proportional to $e^{s(x)}$, where $s(x)$ is its score, can run the draw as a race. Every option gets an independent exponential arrival time $t_x$, and the option with the largest $s(x) - \log t_x$ wins. The value $-\log t_x$ follows a Gumbel distribution, so this is the Gumbel-max trick, and the draw is exact \citep{maddison2014astar}.

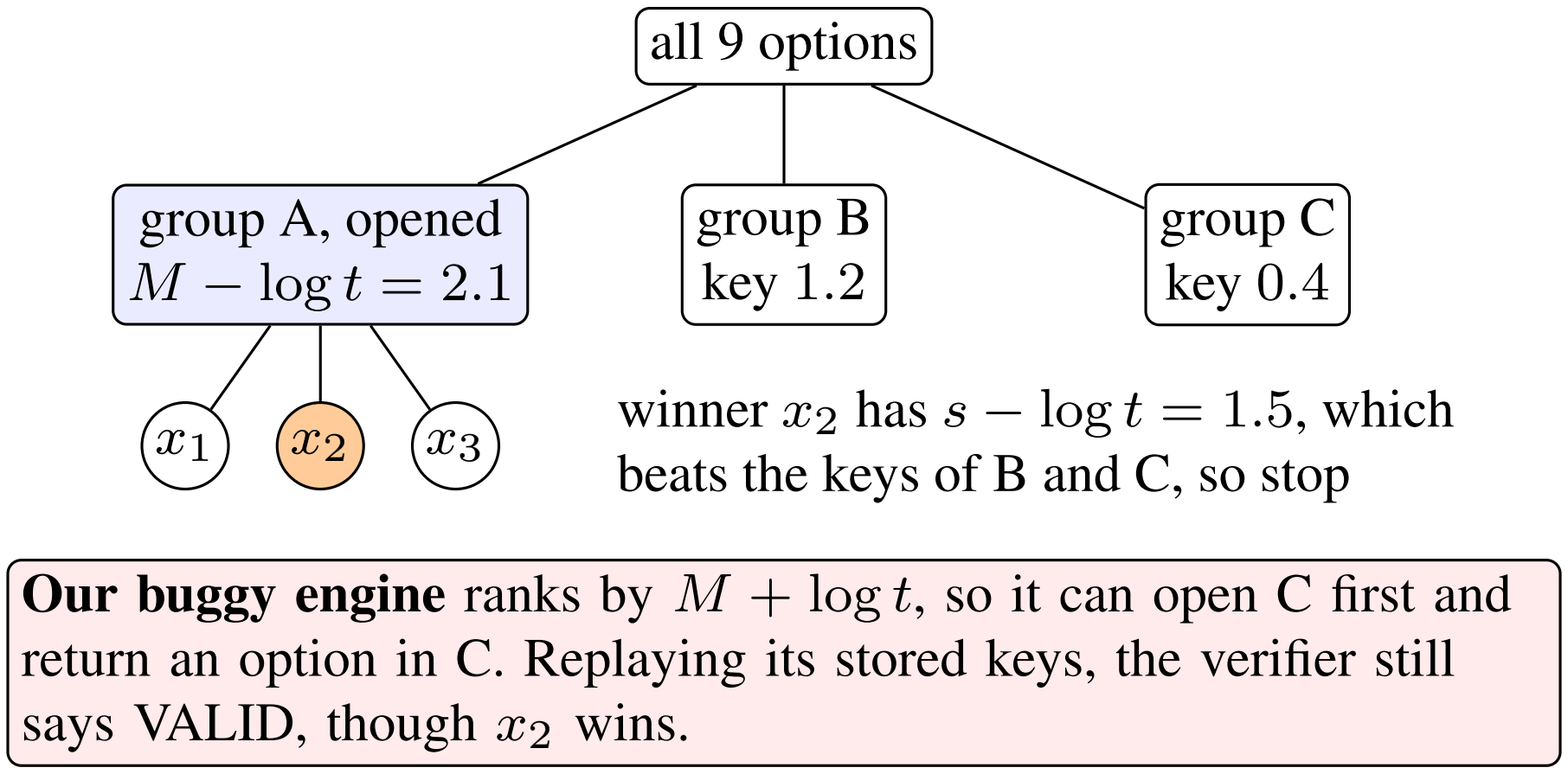
\begin{figure}[t]
\centering
\setlength{\columnwidth}{8.4cm}
\resizebox{0.72\linewidth}{!}{%
\begin{tikzpicture}[x=1cm,y=0.9cm,
  g/.style={draw,rounded corners=2pt,inner sep=2pt,font=\scriptsize,align=center},
  o/.style={draw,circle,inner sep=1pt,font=\scriptsize}]
\node[g] (r) at (3.4,2.2) {all 9 options};
\node[g,fill=blue!8] (a) at (1.0,1.0) {group A, opened\\$M-\log t = 2.1$};
\node[g] (b) at (3.4,1.0) {group B\\key $1.2$};
\node[g] (c) at (5.8,1.0) {group C\\key $0.4$};
\draw (r)--(a); \draw (r)--(b); \draw (r)--(c);
\node[o] (a1) at (0.3,-0.1) {$x_1$};
\node[o,fill=orange!40] (a2) at (1.0,-0.1) {$x_2$};
\node[o] (a3) at (1.7,-0.1) {$x_3$};
\draw (a)--(a1); \draw (a)--(a2); \draw (a)--(a3);
\node[font=\scriptsize,align=left,anchor=west] at (2.4,-0.1)
  {winner $x_2$ has $s-\log t = 1.5$, which\\beats the keys of B and C, so stop};
\node[g,fill=red!8,text width=0.94\columnwidth,align=left,anchor=north] at (3.4,-0.75)
  {\textbf{Our buggy engine} ranks by $M+\log t$, so it can open C first and return an option in C.
  Replaying its stored keys, the verifier still says VALID, though $x_2$ wins.};
\end{tikzpicture}}
\caption{A* sampling over a tree of options. A group's key, $M - \log t$, bounds every option
inside it. The certificate records the winner and the opened groups. The verifier recomputes the
race times and checks that no scored option and no unopened group's key beats the winner. Bottom: the
replay-consistent but wrong run of Section~\ref{sec:case}.}
\label{fig:mechanism}
\end{figure}

To find that winner without scoring every option, A* sampling puts the options in a tree of groups (Figure~\ref{fig:mechanism}). A group's race time $t$ is the earliest arrival among its options, and $M$ is an upper limit, or upper bound, on their scores. No option in the group can beat $M - \log t$, the group's \emph{key}. The search repeatedly opens the group with the largest key, scores its options, and stops when the best option found so far beats every unopened key. Only the root, at the start, and the children of opened groups are candidates for opening. On an exact tie between options, the search keeps the option with the lower id (Section~\ref{sec:construction}). When two unopened groups have equal keys, it opens first the one whose lowest option id is smaller. It returns the full-enumeration winner when the groups split the options without overlap, each $M$ bounds every score in its group, and arrival times are independent of scores.

In our experiments (Section~\ref{sec:cost}) the options are the APIs of retrieved tools, and the groups are the tools. The score of API $x$ of tool $T$ is
\[
s(x) = \beta\,\bigl(\ell_T + \ell_x\bigr),
\]
where $\ell_T \le 0$ and $\ell_x \le 0$ are a scorer's log-probabilities that the tool and the API are relevant to the request. The sharpness $\beta > 0$, an inverse temperature, makes the agent more likely to pick its top option as it grows. Because $\ell_x \le 0$, the value $\beta\ell_T$ bounds every score in group $T$, and we call it the factored limit.

A decision certificate is the record of this search that the agent stores for a later audit. In our construction (Section~\ref{sec:construction}) it holds the seed that fixes the race times, the groups that the search opened, and the winner. The verifier recomputes the race times from the seed and checks that no scored option and no unopened group's key beats the winner, so it need not score every option. Appendix~\ref{app:example} shows the groups, scores and limits of one real decision as an honest record, next to an adversarial record from the blind test of Appendix~\ref{app:tests}.

\section{A three-part test against ground truth}\label{sec:procedure}

A certificate scheme claims that VALID implies a property of the decision. For a sampled pick,
the property is that the pick is the exact winner of the stated race under the agent's stated
scores. We test that claim in three parts.

\paragraph{An exact oracle on small cases.} Build decisions small enough for brute force, trees of up to a few thousand options. With the same random
draws, compute the race winner by full enumeration, and check that the certified pick equals it. Any mismatch on an honest run falsifies the
claim, whatever the verifier says.

\paragraph{Distribution check.} Over many fresh draws, compare each pick's frequency with the
stated probabilities, using a chi-square test on cells pooled to an expected count of at
least 5, the usual rule for the test's p-values to be valid. Because the oracle reuses the scheme's random draws, a scheme can match it draw by draw and still sample from the wrong distribution if those draws are miswired.

\paragraph{Corrupted records.} Corrupt honest records in ways the verifier must reject: a different
winner, a different seed or key, a truncated search, a group whose parent is missing, a malformed field, a non-finite number, and a committed field changed after the seed is drawn. We added the last kind after a check of the code found that our first commitment left out fields (Section~\ref{sec:construction}). The verifier must return INVALID on every one. A verifier that has never
been shown to reject anything is untested, however often it says VALID.

None of these parts is new on its own. Together they combine mutation testing \citep{jia2011mutation}, the
testing of probabilistic programming systems \citep{dutta2018probabilistic}, and differential testing
\citep{mckeeman1998differential} with random inputs as in property-based testing
\citep{claessen2000quickcheck}, and all of them face the test-oracle problem
\citep{barr2015oracle}, the problem of knowing the correct output to compare with. Our contribution is the oracle for this class of claim: exhaustive
enumeration of a small option tree with the race times held fixed, plus the distribution that a randomized pick must follow. Sampler testers such as Barbarik test whether a sampler's outputs follow the stated distribution \citep{chakraborty2019testing,pote2022scalable,bhattacharyya2024selfreducible}, which is our second part. Token-DiFR checks each generated token against the full-vocabulary Gumbel-max draw and tests altered generations \citep{karvonen2025difr}, so it gives an oracle when every option is scored. Our oracle is for verifiers that score only some options, where a replay can agree with itself and still miss the correct winner. These parts test a search given its commitment, and are necessary but not sufficient. They missed our fix's incomplete commitment (Section~\ref{sec:construction}), so they do not replace code review.

\section{Case study: our earlier scheme is replay-consistent but wrong}\label{sec:case}

Our earlier scheme's verifier says VALID on every honest run we tested, yet its certified pick is the correct winner about as often as a uniform random guess. We ran the exact oracle and the corrupted-record check on our earlier scheme, with 25 trees per setting from its own experiments, but not the distribution check. The 800 decisions are one per tree, 25 trees in each of 32 settings, every combination of branching factor 3 or 5, depth 3 or 4, balanced or random tree shape, two values of a limit constant, and the scheme's two modes.

Its record logged, for each group the search touched, the random value drawn, the group's key and the order in which groups were opened, plus the scores of the options it scored and a stop event, the logged point where the search stopped. Its verifier replayed the search from the logged keys and checked that the stop rule held for the logged values.

The case-study trees have 27--625 options each. In these trees the scores depend only on depth and the leaves sit at one depth, so a pick weighted by the scores is no more accurate than a uniform guess: both guesses expect 11.8 of the 800 winners (1.47\%), and the old engine picked 14. Each of the four causes below leaves a record that agrees with itself, so a test that replays honest records passes, and only a comparison with the correct winner sees it.

\begin{figure}[t]
\centering
\includegraphics[width=0.72\linewidth]{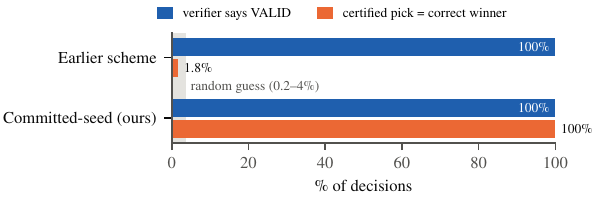}
\caption{Ground-truth test of certificate engines on the trees from the original experiments.
Our earlier scheme certifies the correct winner about as often as a uniform random guess, while its verifier says VALID
on every run. The bottom row is the corrected engine of
Section~\ref{sec:construction}, the committed-seed certificate, which re-derives every race time
from a seed fixed after the agent commits to its scores and limits. The shaded band is the chance that a uniform guess picks the winner in one tree, from 1/625 to 1/27 (0.2--4\%).}
\label{fig:oracle}
\end{figure}

Figure~\ref{fig:oracle} shows the result: our earlier scheme certified the correct winner on 14 of 800 decisions. On the corrupted-record matrix, its verifier accepted a stop field replaced by the word ``bogus'', a missing stop field, and every stored key shifted by $-100$, each on 800 of 800 runs, but it rejected randomly rewritten keys on 799 of 800. We traced the failure to four causes, none of which a replay test can see.

\begin{itemize}
\item \emph{Sign error.} The code ranked groups by $M + \log t$, not $M - \log t$, so a later race time raised a group's key instead of lowering it. The search opened groups out of order and stopped while better options were still unopened. The scheme's specification had the right sign, but the code did not. A comparison with a reference implementation that uses the same random draws would also have found this error. Our oracle is such a comparison, and a replay test is not.
\item \emph{Mismatched randomness.} Each option's final random value came from a hash of its name, unrelated to the race times that ranked the groups, so a group's key no longer bounded its options.
\item \emph{No winner in the record.} The engine returned a pick, but the record did not store it. The verifier replayed the stored keys and checked only that the replay was self-consistent, so it could not check whether the returned pick was the race winner.
\item \emph{Shared race times.} In half the runs, every child of a group reused the parent's race time, although only one child holds the group's earliest arrival.
\end{itemize}

\section{What the test finds in five published verifiers}\label{sec:external}

We then applied the procedure to five published verifiers of randomized ML outputs that we could
run locally, each with a claim we can test against a known ground truth. Under our reading of each claim, none of the five accepted wrong output under a claim it states. Some raise false alarms, and some miss an edit or a watermark that their claims do not explicitly cover. Under edits, Kirchenbauer's detection fell to 23\% under 30\% token substitution. Kuditipudi's detection at level 0.05 held at 65--85\% under 10--30\% edits. TOPLOC missed a flipped prompt token on 37 of 60 records, as its paper warns (Appendix~\ref{app:findings}). A false alarm still does harm, because it accuses an honest party. Like a decision verifier, each returns pass or fail on a claim about model output. TOPLOC
\citep{ong2025toploc} detects changes to a model, prompt, or precision ``with 100\% accuracy,
achieving no false positives or negatives in our empirical evaluations''. The watermark detector
of \citet{kirchenbauer2023watermark} states a false-positive rate, and the distortion-free watermark of
\citet{kuditipudi2024robust}, a race like ours, but seeded by a secret watermark key, states that its sampler matches the model's distribution and that its permutation test gives valid p-values. SynthID-Text \citep{dathathri2024synthid} and the MarkLLM toolkit \citep{pan2024markllm}, tested later at their default settings, complete the five.  None of these claims is about one pick, so these
verifiers received the last two checks, not the exact-winner oracle.

We tested each repository at
a pinned commit, without modifying it, on a laptop: the first three with Qwen2.5-0.5B
\citep{qwen2025qwen25} on its GPU, the last two with GPT-2 \citep{radford2019gpt2} on its CPU. The papers used larger models, so we claim only pass or fail under each paper's stated thresholds. We call a threshold or an outcome registered when a dated analysis plan fixed it before the runs (Appendix~\ref{app:repro}).

We sort findings into three kinds.
\begin{itemize}
\item A \emph{claim violation} is code that breaks the verifier's own stated claim under its stated settings.
\item A \emph{hardening gap} is malformed input, or a mode the library declares unsupported, that the verifier mishandles when no claim covers it.
\item A \emph{detection boundary} is a failure that the verifier's claim does not explicitly cover, either a missed edit or watermark or a false alarm on clean text.
\end{itemize}
Table~\ref{tab:external} gives the counts, and only the first two kinds qualify as defects. The one violation we found and TOPLOC's fp32 hardening gap are both false alarms: Kuditipudi's verifier flags texts that carry no watermark under the tested key, and TOPLOC's verifier rejects honest records. Neither accepts a forgery. Four of the nine boundaries are also false alarms on clean text, and one of them, MarkLLM's Unigram detector below, has the largest false-alarm rate we measured on ordinary unwatermarked text at a verifier's default settings.

TOPLOC accepts a proof list with segments removed, which no claim covers, and the reading of its claim decides whether a missed late token counts. We
read TOPLOC's claim with its own qualifier, ``in our empirical evaluations''. Without that
qualifier, its miss of a late swapped token would count as a violation, giving 1 violation and 3
boundaries. If only claim violations are counted in the metric of Appendix~\ref{app:repro}, which counts what the procedure finds and a verifier's own shipped tests miss, TOPLOC's count is zero, and only the Kuditipudi formula below keeps the registered refuting outcome, a count of zero for every outside verifier, from holding.

\begin{table}[b]
\centering
\small
\setlength{\tabcolsep}{4pt}
\begin{tabular}{@{}lcccc@{}}
\toprule
Verifier & Violations & Hardening & Boundaries & Own tests \\
\midrule
TOPLOC (inference proofs) & 0 & 4 & 4 & 41 \\
Kuditipudi (watermark test) & 1 & 1 & 0 & none \\
Kirchenbauer (watermark test) & 0 & 0 & 2 & none \\
SynthID-Text (watermark test) & 0 & 3 & 1 & 72 \\
MarkLLM (watermark toolkit) & 0 & 0 & 2 & 21 \\
\bottomrule
\end{tabular}
\caption{One of five verifiers has a violation, a break of its own stated claim. A hardening gap is malformed input, or a mode the library declares unsupported, that a verifier mishandles when no claim covers it. A boundary is a failure its claim does not explicitly cover, either a missed edit or watermark or a false alarm on clean text. ``Own tests'' counts each repository's shipped tests.}
\label{tab:external}
\end{table}

\subsection{Defects and boundaries per verifier}

\paragraph{TOPLOC rejects honest fp32 records and misses a late swap.} The library returns raw mismatch counts and leaves the accept decision to the
caller, so we applied the thresholds in Algorithm 2 of the TOPLOC paper. The library wraps proof construction in a handler that catches every exception and
returns empty proofs ``in order to not crash''. With fp32 activations, a precision the paper gives thresholds for, construction stops with the library's own error, ``float32 not supported yet''. The handler hides the failure, and the verifier rejects 60 of 60 honest records. So the inference checker rejects honest records at a precision that its paper covers and its library does not support. The library's examples use bf16, where this error does not
occur. This is a code path, not the numerical nondeterminism that other inference verifiers address
\citep{karvonen2025difr}.

We count this failure as a hardening gap, because the library declares fp32 unsupported. Read against the paper, which gives fp32 thresholds and reports no false positives, it would be a claim violation, and two of five verifiers in Table~\ref{tab:external} would have one.

A swapped token near the response's end was missed on 60 of 60, so a changed ending still passes. TOPLOC's 41 shipped tests never build a proof from a model. The paper set its thresholds on larger models than ours, so these boundaries may differ at the paper's scale. Appendix~\ref{app:findings} gives its other gaps and boundaries.

\paragraph{Kuditipudi et al.: a p-value formula that can return zero.} The permutation test that the paper's experiment scripts call
computes the p-value as the fraction of null draws at or below the observed statistic, while the
repository's own demonstration uses the valid $(c+1)/(n+1)$ \citep{phipson2010permutation}. The library form can return $p=0$,
which a valid test never does, and is never larger than the valid form. A p-value of zero from drawn permutations is a known pitfall \citep{phipson2010permutation}, so what is new here is that the paper's experiment scripts use the form that has it.

With 120 null draws it
flagged 3 of 240 null texts at level 0.01 (95\% interval 0.3--3.6\%), where the valid form
flagged 0 (0--1.5\%). The 240 null texts are 120 texts without a watermark and 120 texts watermarked under another key. The intervals overlap and the library's rate fits the nominal 1\%, so the defect shows only in the pairing: on the same null draws, the valid form flags none of those texts. Under the null, with no ties, the library form flags a text at level 0.01 with probability 2/121, about 1.65\%, at 120 draws, twice the valid form's 1/121, and with probability 51/5,001, about 1.02\%, at 5,000 draws. At the paper's default of 5,000 draws the difference is at most 0.0002, so we do not claim its reported numbers change. The one violation, Kuditipudi's, is a false alarm on honest text, not an accepted forgery. Of the defects, only TOPLOC's fp32 failure affects a setting its paper supports.

\paragraph{Kirchenbauer et al.: boundaries at repeated phrases and across devices.} By default the detector flagged 0 of 614 unwatermarked texts at $z>4$ (95\% upper bound 0.6\%, too few to test its stated rate), detected 224 of 240 watermarked texts, and rejected all nine malformed inputs we tried.

Its boundaries are repeated phrases, where a non-default counting option flagged 11 of 34 repetitive texts at $z>4$ and 13 of 34 at $z>2$, and devices, where text watermarked on the laptop GPU was detected 0 of 150 times on the CPU and 137 of 150 on the GPU. The paper claims nothing across devices, but an audit on a CPU sees no watermark.

These false alarms on repeated phrases, and those of MarkLLM below, replicate a known effect. Repeated n-grams break the independence that the z-test assumes, and not counting repeats at detection time restores the stated rate \citep[Appendix A.3]{kirchenbauer2024reliability}, as \citet{fernandez2023bricks} also show for repeated windows.

\paragraph{SynthID-Text passes both claims we tested.} The two claims are that, averaged over random keys, the watermark keeps the model's next-token distribution, and that its p-value controls false alarms. Recent work finds that a SynthID-Text variant with a weighted-mean score and a normal approximation fails a per-key check of false alarms \citep{gloaguen2026automark}, while we tested only the shipped frequentist detector, with a coarser check. Its one boundary is the one its code documents, and its three hardening gaps are malformed token ids that the detector scores without an error.

\paragraph{MarkLLM: repeated words enter its z-test many times.} MarkLLM's default detectors count every token, as the documented command of the original Unigram code does, so a repeated word or token pair enters the z-test many times. Over 100 random keys, its Unigram detector \citep{zhao2024unigram} flagged 3.8\% of unwatermarked texts, about 1,200 times the rate that a z-test gives at its threshold. Under the key that MarkLLM ships, a public constant that the code of \citet{kirchenbauer2023watermark} also uses, it flagged 0 of 6,000 texts. Anyone who reads the code can compute the watermark under that key, so we report the rate over random keys, where the median key flagged 0.29\% and 72 of 100 keys flagged more than ten times the z-test rate. These detectors state no false-positive rate, so we count these false alarms as boundaries. If a $z$ threshold is read as a stated z-test, MarkLLM's row has one violation. Appendix~\ref{app:findings} gives the tests and rates for SynthID-Text and MarkLLM, and for the sampler of Kuditipudi et al.

\subsection{Passing samplers, and what should count as tested}

\paragraph{Two samplers that pass.} A test that only ever finds defects could itself be broken,
so after the registered runs we also ran all three parts on the reference code of A* sampling \citep{maddison2014astar} and of
stochastic beam search \citep{kool2019stochastic}, at pinned commits. Neither sampler breaks a claim we tested, and the A* sampler has two hardening gaps (Appendix~\ref{app:findings}).

\paragraph{A suggestion for maintainers.} A maintainer of a verifier library today accepts a verifier as
tested when its own suite passes on honest records. TOPLOC's hardening gap survived such a suite, while the Kuditipudi and Kirchenbauer repositories ship no tests at all.
We suggest that a verifier of a single pick should not count as tested until it passes all three checks of Section~\ref{sec:procedure}. This suggestion rests on one verifier of single picks, our own, before and after the fix. A verifier of a whole computation or text needs the last two. The fix for each defect looks small, but we tested only the Kuditipudi fix, by running the valid p-value form.
We reported the defects to the maintainers before we posted this paper, and we will add their answers to the paper.

\section{A certificate that passes}\label{sec:construction}

A certificate built from known parts passes the procedure, which shows that the procedure accepts correct code. Its commitment first had gaps that the procedure missed. Checks of the code outside our tests found them, and we fixed them before the results reported here.

\paragraph{Construction.} We call the corrected design the \emph{committed-seed certificate}. Committing first means the agent cannot fit its choices to the race times. The agent commits to its options and their grouping, its scores, the sharpness $\beta$ that scales every score (Section~\ref{sec:cost}), and the limit it states for every group. Then the auditor, the third party that runs the verifier, supplies a fresh random value, and the seed is derived from the commitment and that value. Unlike ordinary commit-reveal randomness \citep{blum1983coin}, our commitment also covers the score limits.

Every race time comes from HMAC-SHA256 \citep{bellare1996hmac}, a standard keyed hash, applied to the seed and a group's name. The search draws these times from the root down, so a verifier holding the seed recomputes them and trusts nothing else the agent stored about race times. A group's race time, the earliest arrival among its options, is exponential with rate equal to the group's size. The child group that holds this arrival, chosen with probability proportional to its size, keeps it, and every other child gets that time plus a fresh exponential with rate equal to its own size. Because exponential times are memoryless, this gives the same draw as an independent arrival time for every option, as in A* sampling \citep{maddison2014astar}. Search and verifier follow Section~\ref{sec:background}. Every option carries a distinct id. Exact ties go to the lower option id. Ties can also arise without the agent, because race times have finite precision, and the same rule covers them. Algorithm~\ref{alg:verify} gives the verifier.

\begin{algorithm}[t]
\caption{The verifier of the committed-seed certificate. One value beats another when it is larger, or equal with a lower option id. The auditor recomputes every score $s$ and every limit $M$ it uses, and derives every race time $t$ from the seed.}
\label{alg:verify}
\begin{algorithmic}[1]
\Require the tree of groups, the seed, and a record with winner $w$ and opened groups $R$
\State Reject unless $w$ is an option and $R$ starts at the root, repeats no group, and holds the parent of each of its groups other than the root
\State $v \gets s(w) - \log t_w$
\State Reject if a limit on the path from the root to $w$ is below $s(w)$
\For{each group $g$ in $R$}
  \For{each child $c$ of $g$ that is not in $R$}
    \State Reject if $M_c - \log t_c$ beats $v$, with the lowest option id in $c$ for a tie
  \EndFor
  \If{$g$ holds a single option $x \neq w$}
    \State Reject if $s(x) - \log t_x$ beats $v$, or a limit on the path to $x$ is below $s(x)$
  \EndIf
\EndFor
\State \Return VALID
\end{algorithmic}
\end{algorithm}

If every group's limit is at least every score below it, the race times come from the seed, and the scores and limits are finite, a record that this verifier accepts names the option that full enumeration would draw, and the verifier accepts every record that the search writes when it runs to its stop rule. A correct winner with an incomplete record of opened groups can still be rejected.

\begin{proposition}\label{prop:sound}
Suppose the groups form a tree whose leaves are the options, the limit $M_g$ of every group $g$ is at least $s(x)$ for every option $x$ in $g$, including the options of the groups inside $g$, every race time comes from the seed as above, and every score and limit is finite. (i) If Algorithm~\ref{alg:verify} returns VALID on a record with winner $w$, then $w$ is the option with the largest $s(x)-\log t_x$, with ties to the lower id. (ii) It returns VALID on every record that the search writes when it runs until its stop rule.
\end{proposition}

\begin{proof}[Proof sketch]
A group's race time is the earliest arrival among its options, so $t_g \le t_x$ for every option $x$ in $g$, and its key $M_g - \log t_g$ is at least $s(x) - \log t_x$. The opened groups hold the root and the parent of each opened group. So for every option $x$, the deepest opened group on the path to $x$ is either the group of $x$ alone, which line 9 compares with $w$, or has a child that holds $x$ and is not opened, whose key line 6 compares with $w$. A tie at a key is broken with the lowest option id in the child, which is at most the id of $x$, so no option beats $w$, and this proves (i). The search opens a group only after its parent, keeps the best value it has found, and stops when the best unopened key no longer beats it. Because the order that breaks ties is transitive, the kept option beats every option scored so far. The search breaks a tie between keys by the lowest option id in each group, as the verifier does. These are the checks that the verifier repeats, and this proves (ii). Under the assumption on limits, the limit checks in lines 3 and 9 never reject a record, so they matter only when limits are false, as in Section~\ref{sec:cost}. The argument does not need a group's limit to be at most its parent's.
\end{proof}

\paragraph{Threat model.} The adversary is the agent. It chooses its options, grouping, scores,
and limits, and sees all but the auditor's random value before it commits. The auditor is trusted to draw that value fresh, accept at most one commitment per decision, and
recompute every score it uses. We treat HMAC-SHA256 as a pseudorandom function, so the agent cannot predict the race times before it sees the auditor's value. If the committed limits are also true, the
agent cannot make an option win more often than its committed scores give. The certificate does not show the scores or limits are true. Section~\ref{sec:cost} measures what false limits allow.

\paragraph{The engine matches brute force.} It matched brute force on 2,000 of 2,000 random trees with tight limits and on 2,000 of 2,000 with one global limit for every group. A correct implementation must match, so these counts check our code. The harder tests are the attacks on the commitment below and on the limits in Section~\ref{sec:cost}. Appendix~\ref{app:tests} gives the other tests of the engine and its verifier.

\paragraph{Two gaps escaped the tests.} We wrote every test of the engine, some of them with a coding agent. Until a check of the code outside our test suite, the commitment left out the sharpness, the limits, and the grouping, although the Construction paragraph said they were committed. That check found it, not our procedure, because honest runs and our corrupted records both pass with that bug. We added a check that any change to a committed field changes the seed, and an end-to-end test in which the agent changes each committed field after the random value is drawn. The auditor holds the digest it stored first, runs on the agent's hardware, and rejects every case.

A second check of the code found a second gap. The commitment covered the limits of the tool groups but not the root's, so on a tree with three or more levels an agent could change a subgroup's limit after the seed was drawn. The commitment now covers the limit of every group. Both gaps were fixed before the results reported here. The affected cost and attack results were re-run from the cached scores after each fix, and the hardware results were computed after both fixes.

\section{What checking costs, and what it misses}\label{sec:cost}

Checking a record with factored limits costs about as much as re-running A* sampling from the committed seed, so the saving over re-scoring belongs to A* sampling. The verdict also depends on the auditor's setup. Its scorer must match the agent's hardware and precision, or the verifier rejects some honest records. The auditor must also compute the limits itself, or a dishonest agent can change the pick and still pass. Even with both safeguards, the record cannot reveal scores that the agent biased or options that it left out.

\subsection{The saving over re-scoring comes from A* sampling}

We took the 399 ToolBench queries
\citep{qin2024toolllm} whose gold tools lie in one category, and retrieved the 20 tools in that
category most similar to the query, each with at most its 10 most similar APIs. That gave 73
options per query on average, and a gold tool was retrieved in 85\% of queries. Qwen3-1.7B \citep{qwen2025qwen3} scored each tool and each API with the log-probability of answering ``Yes'' to a relevance
question. An option's score is a sharpness multiplier $\beta>0$ times the sum of its tool and API
scores, both at most zero. The code also clamps them at zero, which keeps the zero global limit and the factored limit valid, and the clamp never fired in these runs. A larger $\beta$ makes the agent more likely to pick its top option.

A global limit of zero
costs nothing, and a factored limit, the tool score, costs one model call per tool. We divide the
auditor's model calls by the calls needed to re-score every option, one per tool and one per API, about 93 per query. The auditor pays one call per
limit and one per option the record opens, so the factored cost already includes computing every limit, which is the setup that stops both attacks below. The saving comes from leaving the options in unopened groups unscored.

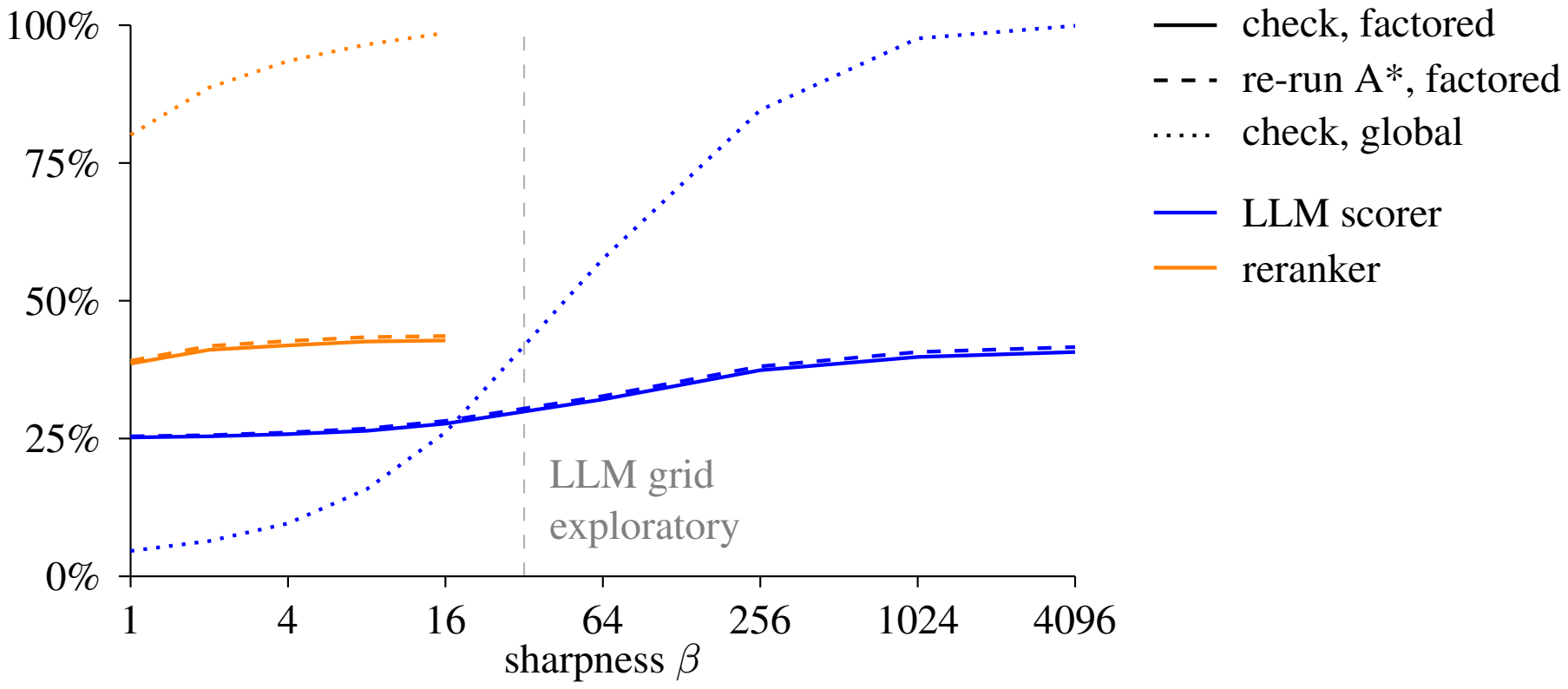
\begin{figure}[t]
\centering
\begin{tikzpicture}[x=0.6cm,y=0.042cm,font=\footnotesize]
\draw[gray!60,dashed] (5,0) -- (5,100);
\node[gray,anchor=south west,align=left] at (5.1,2) {LLM grid\\exploratory};
\draw (0,0) -- (12,0); \draw (0,0) -- (0,100);
\foreach \x/\l in {0/1,2/4,4/16,6/64,8/256,10/1024,12/4096} {\draw (\x,0) -- (\x,-2); \node[below] at (\x,-2) {\l};}
\foreach \y in {0,25,50,75,100} {\draw (0,\y) -- (-0.15,\y); \node[left] at (-0.15,\y) {\y\%};}
\node[below] at (6,-9) {sharpness $\beta$};
\draw[blue,thick] plot coordinates {(0,25.2) (1,25.4) (2,25.8) (3,26.4) (4,27.7) (6,32.1) (8,37.4) (10,39.8) (12,40.7)};
\draw[blue,thick,dashed] plot coordinates {(0,25.4) (1,25.6) (2,26.1) (3,26.8) (4,28.2) (6,32.7) (8,38.1) (10,40.7) (12,41.6)};
\draw[blue,dotted,thick] plot coordinates {(0,4.6) (1,6.4) (2,9.6) (3,15.8) (4,26.1) (6,57.6) (8,84.6) (10,97.6) (12,99.9)};
\draw[orange,thick] plot coordinates {(0,38.6) (1,41.1) (2,41.9) (3,42.6) (4,42.8)};
\draw[orange,thick,dashed] plot coordinates {(0,39.1) (1,41.8) (2,42.7) (3,43.4) (4,43.6)};
\draw[orange,dotted,thick] plot coordinates {(0,80.1) (1,88.7) (2,93.5) (3,96.5) (4,98.6)};
\begin{scope}[shift={(13,100)}]
\draw[thick] (0,0) -- (0.8,0); \node[right] at (0.9,0) {check, factored};
\draw[thick,dashed] (0,-10) -- (0.8,-10); \node[right] at (0.9,-10) {re-run A*, factored};
\draw[thick,dotted] (0,-20) -- (0.8,-20); \node[right] at (0.9,-20) {check, global};
\draw[blue,thick] (0,-34) -- (0.8,-34); \node[right] at (0.9,-34) {LLM scorer};
\draw[orange,thick] (0,-44) -- (0.8,-44); \node[right] at (0.9,-44) {reranker};
\end{scope}
\end{tikzpicture}
\caption{Mean cost in scorer calls, as a share of re-scoring every option, against the sharpness $\beta$. Checking a record with factored limits and re-running A* sampling from the committed seed differ by less than one point at every $\beta$. The global limit saves almost nothing once the agent follows its scores. The reranker ran only on the registered grid.}
\label{fig:cost}
\end{figure}

This saving belongs to A* sampling, not to the certificate. To commit, the agent has already scored every option. An auditor that re-runs A* sampling from the committed seed, with the same limits, pays 0.2 to 0.9 points more than one that checks the record in each setting of Table~\ref{tab:cost}. Checking skips a few calls because the verifier does not re-score the option where an opened group's first arrival lands. The two costs are close by design, because checking a record recomputes the limits that the search's stop rule uses. An auditor that trusts the committed scores needs no scorer calls at all. What the certificate adds is the commitment and a record that ties one action to one draw that anyone holding the seed can check. Figure~\ref{fig:cost} plots both costs against $\beta$.

We fixed the sharpness grid and the thresholds below in a dated analysis plan in our repository before the runs, and we call them registered. Appendix~\ref{app:repro} lists the changes to the plan, and we mark each result that a change added after the fact. On the registered main grid ($\beta\le16$) the agent picks its top option at most 15\% of the time,
because many options score close to zero and stay nearly tied (Table~\ref{tab:cost}). There the
factored limit costs 25--28\% of re-scoring, averaged over the queries, mostly the 20 tool calls. Per category, it ranges from 15\% for Sports to
38\% for Search at $\beta=4$.

No registered setting reached the region we had registered a test
for, agents that pick their top option at least half the time. After seeing this, we extended the grid from $\beta=64$ to $4{,}096$. On this exploratory grid the agent picks its top
option at least half the time from $\beta=256$. In this score-following region the factored
limit costs 37--41\%, between the registered 0.25 and 0.5 thresholds, and the
global limit costs 85--100\%, which saves almost nothing. The registered test asked whether the factored limit costs at least half of re-scoring at every such setting, which would make honest certificates no cheaper than re-scoring for agents that follow their scores, and a quarter was the runner-up threshold. When choices are nearly flat the order
reverses (Table~\ref{tab:cost}). Every honest certificate in these runs, scored and checked on one machine, verified and matched brute force. The auditor in these runs reused the agent's stored scores, and the next subsection tests one that re-scores on other hardware.

\paragraph{A second scorer gives the same verdict.} We re-scored the same options with a cross-encoder reranker on the BGE-M3 backbone, bge-reranker-v2-m3 \citep{chen2024bgem3,baai2024rerankerv2m3}, as the log-sigmoid of its output, also at most zero. Its scores are less tied, so on the registered grid the agent picks its top option at least half the time from $\beta=2$. The registered claim is again not refuted at 0.5 and refuted at 0.25, now on settings fixed in advance. By category the cost ranges
from 23\% for Sports to 60\% for Search at $\beta=4$. Table~\ref{tab:cost} collects the three
cost regimes.

\begin{table}[t]
\centering
\small
\setlength{\tabcolsep}{3pt}
\begin{tabular}{@{}llcccc@{}}
\toprule
Scorer & Grid & $P(\text{top})$ & Factored & Re-run A* & Global \\
\midrule
LLM & registered, $\beta\le16$ & 0.03--0.15 & 25--28\% & 25--28\% & 5--26\% \\
LLM & exploratory, $\beta\ge256$ & 0.64--0.96 & 37--41\% & 38--42\% & 85--100\% \\
Reranker & registered, $\beta\ge2$ & 0.65--0.90 & 41--43\% & 42--44\% & 89--99\% \\
\bottomrule
\end{tabular}
\caption{On average, the factored limit costs 25--43\% of re-scoring every option. $P(\text{top})$ is how often
the agent picks its top-scored option. Medians are lower, for example 33--34\% for the factored
limit with the reranker, because a few decisions open many groups. The factored column includes the auditor's calls to compute every limit. ``Re-run A*'' is the cost of re-running A* sampling from the committed seed with the same factored limits. For every factored and global cell in these three rows, the 95\% bootstrap interval over queries lies within 2.7
points of the mean, and the omitted global cell at $\beta=64$, below the $P(\text{top})$ cutoff, has 3.4 points. We added the reranker
after the registered runs, but ran it only on the registered grid.}
\label{tab:cost}
\end{table}

\subsection{The auditor's scorer must match the agent's hardware}\label{sec:hardware}

The auditor recomputes the scores, so its scorer must match the
agent's. In a later test, we re-scored 25 queries on a CPU in fp32. This moved the agent's fp16 laptop-GPU scores by a median of 0.001 and at most 0.14. The verifier then rejected 1, 0, 4, and 15 of 125 honest certificates at $\beta=1$, $4$, $16$, and $256$. In two cases the true winner
itself changed.

A numerical tolerance does not fix a hardware mismatch. If the auditor compares limits exactly, its own limits drift too, so every honest certificate fails. A tolerance of 0.137, the largest score drift, removes every false alarm. But it lets a wrong winner pass on 14 of 125 certificates at $\beta=1$ and on all 125 at $\beta=256$.

The agent and auditor must share hardware and precision. Otherwise the verifier rejects honest certificates, the same false alarm that TOPLOC's fp32 failure causes. Token-DiFR \citep{karvonen2025difr} compares generated tokens with a trusted reference under the same seed and allows for numerical noise. Whether a check of that kind lets a decision certificate work across hardware is untested.

\subsection{The auditor must compute the limits itself}

\paragraph{Limits that are not committed let an agent change the winner.} The verifier cannot check a limit for options it never
scores. If the limits were not committed, an agent could set them after seeing the seed and
understate the limit of the group holding the true winner. An attempt is a decision in which the false limit changed the winner, such as 287 of the 500 random trees, and it succeeds when the verifier accepts the changed pick. With no checks this succeeds in 242 of 287 attempts on random trees and in 895 of 906 at $\beta=4$ on the
ToolBench queries. That passes the registered 50\% threshold, so the certificate is only as trustworthy as its limits. On the ToolBench queries, at every $\beta$ we ran, with either scorer, the attack succeeds in 98--99\% of attempts. The verifier uses the same false limits as the search, so it can reject such a record only when it re-scores an option above a stated limit, which happened in the attempts where the search had opened part of the understated group.

Random spot checks reduce the share of wrong picks that pass, but slowly. An auditor that
recomputes the true limits of 8 random unopened groups, out of about 18, still accepts the wrong
pick about half the time, and with 4 groups about four times in five. With the reranker about 9
groups stay unopened, and checking 8 of them still accepts over a fifth of the wrong picks. Across settings and scorers, 8 checks let 21--56\% of the wrong picks through.

\paragraph{Committed false limits change few picks, but most of those pass.} Committing the limits removes the targeting, because the
agent must choose them before the seed exists. In a test we added after the registered analysis, an agent understated the limit of one tool group in advance, such as a competitor's. That changed the pick in only 213 of 9,975 draws at $\beta=4$ (2.1\%). The verifier accepted 211 of the changed picks, and 114 still passed an auditor who checked
8 groups. With the reranker at the same $\beta$, 450 of 9,975 picks changed and 437 were accepted.

If the auditor computes every limit itself from the tool scores, which form the first stage of an option's score, then by construction neither attack can succeed, at the cost reported above, so we recommend only that setup. On other hardware the same setup still rejects some honest certificates (Section~\ref{sec:hardware}). The auditor chooses the limits, and it must not profit from the pick, because a colluding auditor
can choose the random value. A neutral dispute service fits, and a platform that sells tool placement does
not. It should use factored limits, because global limits save almost nothing for a score-following agent.

\subsection{A random re-check finds repeat cheaters almost as well}\label{sec:recheck}

Instead of a certificate, an auditor could fully re-score a random share $f$
of decisions and trust the rest. We added this baseline to the analysis plan before we wrote any of its code, and set $f$
to the certificate's mean cost, 26\% (LLM, $\beta=4$) to 43\% (reranker, $\beta=8$). When the auditor computed the limits itself, the certificate rejected every wrong pick from false limits and every fabricated winner. With each scorer, the verifier rejected a fabricated winner 1,995 of 1,995 times. The random sample caught a share of these wrong picks close to $f$, for example 42\% with the reranker at $\beta=4$. Neither caught re-drawing without a
committed seed, because a re-drawn pick is the true winner under the seed that the agent stores.

Against a repeat cheater, the random sample does almost as well. Wherever the agent follows its scores, it caught an agent that cheated 5
times with probability 0.90 to 0.94 (0.77 for the LLM at
$\beta=4$), and one that cheated 20 times almost always. So the certificate's value is not in catching repeat cheaters, but in checking every disputed decision at 57--74\% less than re-scoring. Re-running A* sampling from the same commitment saves almost as much (Table~\ref{tab:cost}), so this saving belongs to A* sampling.

Re-scoring every option, after a commitment to the scores and the seed, is the plain way to settle a dispute. Where the agent follows its scores, the certificate saves 57--63\% of those scorer calls, and the 74\% comes from the LLM at $\beta=4$, where the agent picks its top-scored option at most 15\% of the time.

\subsection{The certificate does not cover biased scores, omitted options, or a colluding auditor}

It certifies only the draw from the options and scores that the agent stated. If the agent biases
its scores, or leaves options out before it commits, the record cannot show that. Leaving out the
tool group most likely to win changes the pick whenever that group would have won. By the exact win probabilities, that happens in 92\% of draws with the reranker at $\beta=4$
and in 24\% with the LLM. The verifier accepted all 1,995 such certificates for each scorer. Our options come from a deterministic retriever, and an
auditor that reruns it found the missing tool in 399 of 399 queries, as it must by construction,
with no false alarms or model calls. Without a candidate set that the auditor can recompute, nothing catches omission.

Without commitment, an agent that controls the seed can re-draw. With 64 re-draws, a random target group won in 63\% of queries with the LLM, against 4.8\% for one draw. Averaging $1-(1-q)^{64}$ over each query's one-draw win probability $q$ predicts 62\%. With the reranker the target group's win rate rose from 5.0\% to 8.8\% (8.4\% predicted). These runs used $\beta=4$. A second run of the attack at that $\beta$, in the random re-check comparison of Section~\ref{sec:recheck}, reached the target group in 243 of 399 queries with the LLM and in 45 of 399 with the reranker. A colluding auditor
can choose the random value itself, and so give the agent back the power to re-draw. Reading a public randomness beacon, a service that publishes fresh random values, after the commitment would remove the need to trust the auditor's random value, and so would verifiable random sampling on a quantum computer \citep{zhu2026vrs}. We did not test either. Even beacons built on verifiable random functions \citep{micali1999vrf}, whose outputs anyone can check, leave some room for grinding, which means trying many inputs until the random value favors one side \citep{gazi2025grinding}.

\section{Related work}

\paragraph{Verified but wrong.} Bugs survive in verified systems and specifications
\citep{fonseca2017empirical,kobeissi2026theatre}. A verifier that accepts an invalid witness, the secret input that a proof is about, is the
main soundness failure in deployed SNARKs, succinct proofs that a computation ran \citep{chaliasos2024sok}. Fuzzers found 85 bugs in real circuits
\citep{takahashi2025zkfuzz} and eleven bugs in three of six zero-knowledge virtual machines \citep{hochrainer2025arguzz}. These
tools search for inputs that break consistency, and privacy audits estimate a violation rate statistically \citep{jagielski2020auditing}. Our oracle instead enumerates small cases and gives the exact answer for a randomized pick. Concurrent work found reward verifiers
that pass runs with unrequested side effects \citep{abrich2026loopholes} and grader errors that
reorder agent leaderboards \citep{liu2026instrument}.

\paragraph{Agent accountability.} Tamper-evident agent logs and replayable run recorders show whether a record was edited after the fact \citep{bindschaedler2026flight,ardebili2026novafabric}. Signed tool receipts show that a tool call happened, not that a sampled choice was fair \citep{basu2026toolreceipts}.  We show that an unedited record can still certify the
wrong pick. \citet{yeon2025llmcert} bound how often an agent's tool selection meets a safety specification, while we check whether one pick's certificate is truthful. Our construction uses A* sampling
\citep{maddison2014astar} and an HMAC-SHA256 keyed hash, and claims nothing new about either. Its commitment is commit-reveal coin flipping \citep{blum1983coin} extended to the score limits.

\section{Limitations and conclusion}\label{sec:conclusion}

Our failure case is our own earlier code, and the outside verifiers received only the last two checks, the distribution check and the corrupted records. The case-study trees give every option the same score, so we did not test the old engine on unequal scores. The exact checks ran on our scheme and two samplers, and we have not run the exact oracle on an outside verifier of single picks. Five outside targets are a small sample, and in these five, one claim violation and one hardening gap raise false alarms, which does not show how common such defects are. That violation, in Kuditipudi's p-value formula, has a small effect at its defaults.

Our scores come from
a small local LLM and a prebuilt reranker, not a deployed agent's scorer, and with the LLM the score-following region needed a $\beta$ grid chosen after seeing the data. In the cost runs the auditor reused the agent's stored scores and re-scored on other hardware only the 25 queries of Section~\ref{sec:hardware}, so we have not run an independent auditor end to end. Closed models without per-option scores are out of scope, as are agents that always take their top option. So are tool-calling and thinking-mode agents that write a call as text, unless their harness turns the choice into a draw over committed scores. We measured cost in scorer calls at about 73 options per decision, not in wall-clock time, tokens, or batched calls, and not at 1,000 or more options.

We know of no party that settles disputed agent picks today, so a neutral auditor is an assumption of this paper. The auditor we have in mind is a dispute service that does not profit from the pick. Omission stays open when the auditor cannot recompute the candidate set, and so do collusion with the auditor and grinding of the random value.

We tested one pick per decision, not multi-step traces or changing tool sets, and our procedure
missed two commitment gaps in our fix (Section~\ref{sec:construction}). The author of the broken engine tested the fix, helped by a coding agent blind to the code. So we would trust an outside replication most.

Some parts stayed untested. In the case study we did not fix the causes one at a time, so we cannot say how much of the failure each one explains. We did not attack the grouping. We also did not test selective abort, in which the agent sees the random value, drops the decision, and commits again, so the auditor must be able to tell that two commitments belong to one decision. For the hardware drift, we did not try a stricter rule that accepts only when the winner beats every rival and every unopened key by more than the drift, and otherwise opens more groups.

Within those limitations, brute force and corrupted records found a failure that honest-record replay tests missed. A passing certificate still rests on limits the auditor computes, at about two-fifths of re-scoring when the agent follows its scores, so it suits only settings that must settle every dispute. That cost is about the cost of re-running A* sampling from the committed seed, so what the certificate adds is a committed draw that an auditor can check, not a saving.

Code and data will be released by SolarWinds at a later date.

\section*{AI Use Statement}
The author used Claude (Anthropic), through Claude Code and under the author's direction, to write and run most of the experiment code, to check the numbers in the text against the result files, and to draft most of the text, which the author revised and in parts rewrote. A separate coding agent, given only a description of the method and the function signatures, wrote the black-box tests of Appendix~\ref{app:tests}. The questions, the design and the claims are the author's decisions, and the author is responsible for the content.

\bibliographystyle{plainnat}
\bibliography{refs}

\appendix

\section{Reproducibility and deviations}\label{app:repro}

A dated analysis plan file, written on 2026-10-14, fixed the measured quantities, the thresholds, and the outcomes that would refute the claims of Sections~\ref{sec:external} and~\ref{sec:cost} before any code for those experiments existed. It will be released with the code. Two pieces of code ran one day earlier, a certificate engine with its tests and the case study of Section~\ref{sec:case}, so the case study is a retrospective measurement and not a forward test. The file was amended twelve times between 2026-10-14 and 2026-11-06. Each amendment is dated and says whether it came before or after the data it affects, and Table~\ref{tab:repro} gives the status of each result.

The registered forward question asked how many of four verifiers, our scheme and three outside ones, the procedure exposes as accepting wrong records. Read as wrong records accepted under a claim the verifier states, the answer is one, our own scheme. Read as any edited record accepted, TOPLOC also counts, through its boundaries. The registered metric counts what the procedure finds and a verifier's own shipped tests do not. Its refuting outcome was a count of zero for every outside verifier, and TOPLOC's count is 5. TOPLOC's count of 5, under the registered metric, is its fp32 failure plus its
four boundaries. Its other three hardening gaps, from malformed input such as a garbage proof string, are not in that count, because TOPLOC states no contract for malformed input and we logged them apart.

Kuditipudi's count is 1, its p-value formula, which moves results by at most 0.0002 at its defaults. Counting only claim violations, as Section~\ref{sec:external} does, TOPLOC's count is 0, so only that formula keeps the refuting outcome from holding.

Three analysis changes came after results. On 2026-11-02 both commitment gaps of Section~\ref{sec:construction} were fixed, and the cost and attack results were re-run from the cached scores, with no new model calls. The hardware results of Section~\ref{sec:cost} were computed after both fixes. On 2026-11-06 the confidence intervals of the cost and false-limit results were changed to resample queries, because the random values of one query share its tree, and the point estimates did not change. On the same day the chi-square tests of the two samplers and of the engine's pick frequencies were re-run on the same seeds with cells pooled to an expected count of at least 5, because the first runs passed smaller cells to the test and their p-values were not valid.

No sample size was set by a power analysis. The 399 queries are every query in the ToolBench G1 answers whose tools lie in one category \citep{qin2024toolllm}. Each query keeps its 20 most similar tools and at most 10 APIs per tool. That cap was set before any analysis, because some retrieved tools carry more than a hundred APIs and scoring all of them was too slow, and the 21 queries scored before the cap were discarded unanalysed. Each query was run with 5 random values. The null texts for SynthID-Text and MarkLLM are the same 6,000 answers written by a Gemma model, which ship with the SynthID-Text code. The other sizes, such as the 120 null draws for Kuditipudi or the 2,000 random trees for the engine, have no recorded reason, and the confidence intervals in the text show what each size can resolve.

\begin{table}[!htbp]
\centering
\small
\renewcommand{\arraystretch}{1.15}
\begin{tabular}{@{}>{\raggedright\arraybackslash}p{4.1cm}>{\raggedright\arraybackslash}p{5.2cm}>{\raggedright\arraybackslash}p{6.2cm}@{}}
\toprule
Result & Status & Note and result files \\
\midrule
Case study (Section~\ref{sec:case}) & Retrospective & Run on 2026-10-13, one day before the file; \texttt{oracle\_study.json} \\
TOPLOC, Kirchenbauer, Kuditipudi (Section~\ref{sec:external}) & Registered; targets amended 2026-10-14, before any code & \texttt{e2\_*.json}, \texttt{own\_tests.json} \\
Kuditipudi malformed input & Exploratory; not in the file, run 2026-11-18 after the registered runs & \texttt{e2\_kuditipudi\_malformed.json} \\
SynthID-Text, MarkLLM, original Unigram code & Added 2026-11-06, before any code; not in the original registration & How to classify an inflated MarkLLM rate was fixed before the run; \texttt{e8\_*.json}, that is \texttt{e8\_synthid.json}, \texttt{e8\_markllm.json}, \texttt{e8\_unigram\_orig.json} \\
A* sampling and stochastic beam search & Added 2026-11-02, after the registered results; not registered. The full beam-search step was added 2026-11-06, before its code & \texttt{e6\_*.json}, \texttt{e9\_sbs\_step.json} \\
Engine tests (Section~\ref{sec:construction}, Appendix~\ref{app:tests}) & Tests of our code; not registered & \texttt{random\_tree\_checks.json}, \texttt{adversarial\_*.json}, \texttt{tests/} \\
Blind oracle and attacks & Tests of our code; not registered & \texttt{blackbox\_*.json} \\
Checking cost, LLM, $\beta\le16$ (Section~\ref{sec:cost}) & Registered; data plan amended 2026-10-14, before any scores & \texttt{audit\_cost*.json} \\
Checking cost, LLM, $\beta$ from 64 to 4,096 & Exploratory; added 2026-10-30, after the registered grid did not reach the registered region & \texttt{audit\_cost*.json} \\
Reranker scorer & Added 2026-11-02, after the registered results; not registered; run on the registered grid & \texttt{audit\_cost\_bge.json} \\
Different hardware, 25 queries & Exploratory; not in the file & \texttt{scorer\_reproducibility.json} \\
Hardware tolerance & Added 2026-11-06, before any code & \texttt{e11\_tolerance.json} \\
False limits, not committed & Registered & \texttt{dispute*.json} \\
False limits, committed & Added 2026-11-02, after the registered analysis; not registered & \texttt{dispute*.json} \\
Re-drawing and a fabricated winner & Registered & \\
Random re-check baseline & Added 2026-11-06, before any code & \texttt{e7\_sampling\_baseline*.json} \\
Omission & Added 2026-11-06, before any code & \texttt{e10\_omission.json} \\
Who acts on the result (Section~\ref{sec:external}) & Changed 2026-11-04, after the results & The registered role was a maintainer of an agent receipt or audit library, or an auditor of agent logs \\
\bottomrule
\end{tabular}
\caption{Status of each result. Registered means fixed in the analysis plan file before the data. Added means written into the file later, with its date and whether it came before any code. Exploratory means not in the file, or chosen after seeing the data. The result files will be released with the code.}
\label{tab:repro}
\end{table}

\FloatBarrier
\section{An example record}\label{app:example}

This appendix shows one real decision from Section~\ref{sec:cost}. The ToolBench query reads ``Could you please provide me with the 5-day forecast for Jackson Hole? I'm particularly interested in the weather conditions during the mornings and evenings, \ldots''. Retrieval returns 20 weather tools with 48 APIs in all, and the gold tool, ski\_resort\_forecast, is one of them. Each tool is a group, and each API is an option. Table~\ref{tab:example} shows four of the 20 groups at $\beta=4$, with the scores of the LLM scorer.

\begin{table}[!htbp]
\centering
\small
\begin{tabular}{@{}lcclr@{}}
\toprule
Tool (group) & APIs & Limit $\beta\ell_T$ & Best API, its score $s(x)$ & Group wins \\
\midrule
easy\_weather & 10 & $-0.011$ & Daily forecast (5 days), $-0.072$ & 21.1\% \\
ski\_resort\_forecast (gold) & 3 & $-0.055$ & 5 Day Forecast, $-0.081$ & 8.2\% \\
vision\_weather\_map & 4 & $-0.010$ & 5 day / 3 hour forecast data, $-0.042$ & 7.9\% \\
weather\_report\_live & 1 & $-7.963$ & GET the weather information \ldots, $-8.122$ & below 0.1\% \\
\bottomrule
\end{tabular}
\caption{Four of the 20 groups of one ToolBench decision at $\beta=4$. ``Group wins'' is the exact chance that the pick falls in the group.}
\label{tab:example}
\end{table}

The scores are close to zero and nearly tied. So the best single option, vision\_weather\_map's ``5 day / 3 hour forecast data'', wins only 3.1\% of draws, and the group with the most options wins most often.

\paragraph{Honest record.} The agent commits the 48 options, their grouping, the scores, $\beta$, and the 20 limits. The auditor then supplies its random value, and the seed follows from the commitment and that value. The search derives each group's race time from the seed, opens the group with the largest key, and stops when the best option found beats every unopened key. A group such as weather\_report\_live, whose limit lies far below the others, is never opened, so the auditor never re-scores its API, which the agent scored to commit. The verifier recomputes the race times from the seed, computes the limits, re-scores the options of the opened groups, and checks the stop rule.

\paragraph{Adversarial record.} In one trial of the blind false-limit test of Appendix~\ref{app:tests}, on a random tree with 22 options, the agent understated the limit of one group. Under the true limits the winner is option 11. The certificate named option 20, and the verifier returned VALID after one scorer call. Committing the limits before the seed, and having the auditor compute them, removes this attack (Section~\ref{sec:cost}).

\FloatBarrier
\section{Findings per verifier}\label{app:findings}

Table~\ref{tab:findings} breaks down the counts of Table~\ref{tab:external}, one test per row.

\begin{table}[!htbp]
\centering
\small
\renewcommand{\arraystretch}{1.1}
\begin{tabular}{@{}>{\raggedright\arraybackslash}p{2.3cm}>{\raggedright\arraybackslash}p{5.0cm}>{\raggedright\arraybackslash}p{5.4cm}>{\raggedright\arraybackslash}p{2.4cm}@{}}
\toprule
Verifier & Test & Result & Kind \\
\midrule
TOPLOC & fp32 activations & construction stops; 60 of 60 honest records rejected & hardening gap \\
 & NaN activation & ignored; the record passes & hardening gap \\
 & garbage proof string & mishandled & hardening gap \\
 & proof list with segments removed & checked only on the segments that remain & hardening gap \\
 & one flipped prompt token & missed on 37 of 60 & boundary, miss \\
 & a swapped token near the end & missed on 60 of 60 & boundary, miss \\
 & an injected system directive & missed on 2 of 60 & boundary, miss \\
 & noise on one of 24 layers & missed up to 0.7 times the weight spread & boundary, miss \\
\midrule
Kuditipudi & p-value of the experiment scripts & can return $p=0$; flagged 3 of 240 null texts at level 0.01, the valid form 0; at most 0.0002 at 5,000 draws & violation \\
 & sampler distribution & 10 of 10 chi-square tests pass & pass \\
 & negative token ids & a p-value returned, not an error & hardening gap \\
 & five other malformed inputs & errors raised & pass \\
\midrule
Kirchenbauer & default null texts, $z>4$ & 0 of 614 flagged & pass \\
 & nine malformed inputs & all rejected & pass \\
 & repeated phrases, non-default counting & 11 of 34 flagged at $z>4$ & boundary, false alarm \\
 & GPU-watermarked text checked on a CPU & detected 0 of 150 & boundary, miss \\
\midrule
SynthID-Text & distribution over keys & 6 of 6 chi-square tests pass & pass \\
 & false alarms, 100 keys & 0.96\% at level 0.01, 4.9\% at 0.05 & pass \\
 & context recurring after 1,024 contexts & 5.0\% at level 0.01 & boundary, false alarm \\
 & token ids as floats, negative, or above the vocabulary & scored without an error & 3 hardening gaps \\
\midrule
MarkLLM & Unigram, all tokens, 100 keys & 3.8\% flagged at $z>4$; 0 of 6,000 under the shipped key & boundary, false alarm \\
 & KGW, repeated token pairs & 0.19\% flagged; ``the'' 300 times at $z=17$; 1 of 6,000 under the shipped key & boundary, false alarm \\
 & empty, missing, or non-string input & errors raised & pass \\
\bottomrule
\end{tabular}
\caption{Each finding behind Table~\ref{tab:external}, with the test that produced it. A pass row is a claim we tested that held.}
\label{tab:findings}
\end{table}

The paragraphs below give the full results that Section~\ref{sec:external} summarizes for TOPLOC, Kirchenbauer et al., the sampler of Kuditipudi et al., SynthID-Text, MarkLLM, and the two samplers that pass.

\paragraph{TOPLOC.} Besides fp32, its hardening gaps are a NaN activation, a garbage proof string, and a
proof list with segments removed, which is checked only on what remains because Python's
\texttt{zip} pairs proofs with segments only up to the shorter list. With one NaN in the activations that the verifier recomputes, it raised no error and still passed the honest record. TOPLOC missed a flipped prompt token on 37 of 60 records, as its paper warns, and an
injected system directive on only 2 of 60. A token swapped near the start of the response was missed on 0 of 60 records, and one near the middle on 2 of 60. Noise on one of 24
layers was missed on most prompts up to 0.7 times that layer's weight spread, caught from 1.0 times.

\paragraph{Kirchenbauer et al.} The detector gave no score for 6 repetitive texts from a model, out of 620 unwatermarked texts, so the false-alarm count uses the other 614. Under a wrong key, the detector flagged 9 of 240 watermarked texts at $z>2$ (3.75\%, 95\% interval 1.7--7.0\%), where a z-test gives 2.3\%, and none at $z>3$ or $z>4$. These $z$ values do not fit a standard normal (Kolmogorov-Smirnov $p=0.004$). Detection fell to 29\% for a text cut to a quarter and to 23\% under 30\% token substitution, and earlier work reports paraphrase losses \citep{kirchenbauer2024reliability,krishna2023paraphrasing}.

\paragraph{The sampler of Kuditipudi et al.} The sampler passed 10 of 10 chi-square tests (lowest $p$ 0.034, not rejected after Holm correction \citep{holm1979simple}). Detection at level 0.05 held at 65--85\% under 10--30\% edits, with 20 texts per
condition, so the intervals are wide (41--85\% for 13 of 20). At level 0.01 we detected nothing, because 60 null draws allow no p-value below $1/61$, our budget's floor. This edit test used the valid p-value form and 60 null draws, fewer than the 120 of Section~\ref{sec:external}. A malformed-input probe that we added after the registered runs found one hardening gap in Kuditipudi's detector, because negative token ids return a p-value instead of an error. Five other malformed inputs, such as empty or float input, raise an error. Two valid inputs, a single token and one token repeated, return p-values. CertMark
\citep{batorski2026certmark} also seeds an exact Gumbel-max sampler, untested here.

\paragraph{SynthID-Text.} We added the reference code of SynthID-Text
\citep{dathathri2024synthid} at its default configuration, with GPT-2 on the CPU, which its code
supports. Its repository states both claims we tested, with their
limits. Averaged over random keys, the watermarked next-token distribution matched the model's in
6 of 6 chi-square tests with 20,000 keys each ($p$ from 0.14 to 0.99). Its p-value controlled false alarms as stated. We used 100 random keys and 6,000 answers from another model that carry no watermark under the tested keys. It flagged 0.96\% at level 0.01 and 4.9\% at 0.05, and no key flagged more than twice the level. The worst key flagged 1.6\% at level 0.01, and on 96 GPT-2 texts without a watermark the key of its default configuration flagged 3 at that level, a rate whose 95\% interval contains the stated rate. We did not run the per-key check of \citet{gloaguen2026automark}, which uses 1,000 keys and 20,000 texts per key and allows at most 5\% of keys a high rate.

Its one boundary is the one its code documents. A context that recurs more than 1,024 contexts later is
not masked, and on such texts the rate at level 0.01 rose to 5.0\%, and to 11.8\% at 0.05. These texts are 5 sequences of random tokens in which a block of 1,124 tokens appears twice, scored under 2,000 keys. On 5 random-token sequences of the same length with no recurrence, the rates were 1.1\% and 5.2\%. It detected 96 of 96
watermarked GPT-2 texts at level 0.01. Its three hardening gaps are token ids given as floats, as negative numbers, or far above any
vocabulary size, which the detector scores without an error.
SynthID-Text passes, and its 72 shipped test functions include a check of the exact binomial tail.

\paragraph{MarkLLM and the original Unigram code.} MarkLLM \citep{pan2024markllm} reimplements many watermarks. Its default detectors for the Kirchenbauer scheme (KGW) and for Unigram \citep{zhao2024unigram} flag a text when $z>4$. A z-test crosses that threshold on 0.003\% of unwatermarked texts. Both count every
token, as the documented command of the original Unigram code does. In Unigram a word used 15 times enters the count 15 times with one shared draw. In KGW a repeated token pair does. Over 100 random keys and the same 6,000 texts,
MarkLLM's Unigram flagged 3.8\% (95\% interval 2.3--5.4\%), about 1,200 times that z-test rate,
and one key flagged 39\%. The median key flagged 0.29\%, and 72 of 100 keys flagged more than ten times that rate. KGW flagged 0.19\% over 10 keys and 1,000 of the texts, 60 times that rate, with 4 of the 10 keys above ten times it, and flagged the word
``the'' repeated 300 times at $z=17$. Under the shipped key, Unigram flagged 0 of 6,000 texts (largest $z$ 3.51), and KGW flagged 1 of 6,000 (largest $z$ 4.71). On 16 texts that MarkLLM watermarked under that key, Unigram detected 15 and KGW 16.

The original code, at its default $z>6$, flagged 2.2\% (1.1--3.5\%) of the texts with 200 or more tokens, where a z-test gives $10^{-9}$. One key flagged 40\% of them, and at $z>4$ the rate was 8.7\%. At $z>4$ its worst key flagged 84.8\% of them. Its unique-token test, which states a false-positive rate, kept that rate: 0.74\% at level 0.01
and 0.06\% at 0.001. The all-token detectors state no rate, so we count these as boundaries. If a $z$ threshold is read as a stated z-test, MarkLLM's row has
one violation. Its input checks held, since empty, missing, or non-string inputs raised errors.

\paragraph{Two samplers that pass.} The beam-search step ran
unmodified under PyTorch 1.4, which its code needs, on toy models small enough to enumerate. With
every random draw recorded, our own float64 version of the paper's formulas chose the same
candidates in all 5,000 steps checked. In 80,000 runs, the first two picks followed sampling without replacement (chi-square $p$ from 0.18 to 0.97). Non-finite scores hit the authors' assertion, which stopped the search. A beam wider than the number of leaves also stops it, with an error that the selected index is out of range. A dictionary of the wrong size has no effect, because the step reads the size from its input.

The A* sampler matched closed-form ground truth in
all 5,005 checks and exact enumeration with $p$ from 0.35 to 0.94. No test was
rejected after Holm correction, which adjusts p-values for the number of tests. The A* sampler has two hardening gaps. With the authors' softmax example, a NaN score makes it loop forever, and Gumbel values below about $-709$ overflow, which broke 2 of 2,529 round-trip checks. Both failures are extreme inputs that we added by hand, and none of the random inputs failed. Empty input, by contrast, raises an error.

\FloatBarrier
\section{Tests of the engine}\label{app:tests}

The engine matched brute force on the random trees of Section~\ref{sec:construction}. It also matched on 14,998 trees from another generator with extreme, tied, and loose-limit cases. Its pick frequencies matched on six tree shapes with 6 to 68 options and 20,000 draws each (chi-square $p$ from 0.24 to 0.99, no Holm rejection). The verifier rejected all 8,000 wrong-winner records on the trees of Figure~\ref{fig:oracle}, every corrupted record on 500 random test trees, and all 116,072 wrong winners on 89 small trees. A verifier that re-derives the winner from the seed rejects such records by construction, so these counts check our code, and the attacks on the limits and on the commitment are the harder tests.

Our own attacks found that the engine once mishandled an agent-made exact tie and a non-finite score. Both are fixed and tested. A separate coding agent saw only a description of the method, as in Sections~\ref{sec:background} and~\ref{sec:construction}, and the function signatures, and wrote its own oracle and attacks. Against that oracle, the engine accepted none of 254,304 wrong-winner certificates on 179 small trees and matched it on 6,000 of 6,000 trees. The coding agent's false-limit test reproduced the gap of Section~\ref{sec:cost}: 39 of 64 changed picks passed the verifier. These tests check that the code follows the A* sampling theorem, and they do not test the theorem itself.

\end{document}